\documentclass[10pt,twocolumn,letterpaper]{article}

\usepackage[pagenumbers]{cvpr} 

\definecolor{cvprblue}{rgb}{0.21,0.49,0.74}
\usepackage[pagebackref,breaklinks,colorlinks,allcolors=cvprblue]{hyperref}
\usepackage{multirow}
\usepackage[most]{tcolorbox}
\def\confName{CVPR}
\def\confYear{2027}

\title{When Reasoning Overrides Seeing: Diagnosing Conflicts Between Visual Evidence and Reasoning Chains in Multimodal Judges}

\author{
Yaying Chen\textsuperscript{1,2*}, 
Kelu Yao\textsuperscript{2*}, 
Junxiao Xue\textsuperscript{1,2}, 
Zenan Chen\textsuperscript{4}, 
Shanji Liu\textsuperscript{1,2}, 
Yekai Huang\textsuperscript{1,2}, \\
Chenghui Lv\textsuperscript{1,2}, 
Xiangyang Miao\textsuperscript{1,2}, 
Wen Shen\textsuperscript{3$\dagger$}, 
Chao Li\textsuperscript{2$\dagger$}
\\
{\small \textsuperscript{1}Zhejiang University, Hangzhou \quad
\textsuperscript{2}Zhejiang Lab, Hangzhou \quad}
{\small \textsuperscript{3}Tongji University, Shanghai \quad
\textsuperscript{4}Lingnan University, Hong Kong SAR}\\
{\small China}
\\
{\small \textsuperscript{*}Equal contribution. \quad \textsuperscript{$\dagger$}Corresponding authors.}
}

\begin{document}
\maketitle

\begin{abstract}

Recent evaluation work provides vision-language model (VLM) judges with both an evaluated model's final answer and its accompanying reasoning chain, aiming to help judges detect errors that are hard to identify from the answer alone. However, when the reasoning appears plausible but is incorrect, it remains unclear whether a VLM judge will detect the conflict with visual evidence and make the correct decision, or be misled into an incorrect judgment. To investigate this question, we construct a controlled benchmark comprising natural model-error reasoning chains and paired-image reasoning chains. We evaluate diverse VLM judges by fixing the image, question, and incorrect generated answer while varying whether an erroneous reasoning chain is provided. The results show that erroneous reasoning chains can mislead a VLM judge into accepting an incorrect generated answer that it correctly rejects under answer-only judging. To further investigate the source of the misleading effect, we decompose reasoning chains into two stages: visual observation and subsequent inference. We then extend this benchmark with stage-controlled reasoning chains that introduce an error at a designated stage. We find that observation errors exert a stronger misleading effect than subsequent inference errors across all judges, indicating that observation errors are the primary source of the effect. Our benchmark and stage-level diagnostics support evaluating and improving VLM judges' reliability in verifying visual observations against the image and checking whether subsequent inference follows from them, rather than relying on reasoning-chain fluency.
\end{abstract}    
\section{Introduction}
\label{sec:intro}

\begin{figure}[t]
  \centering
  \includegraphics[width=\linewidth]{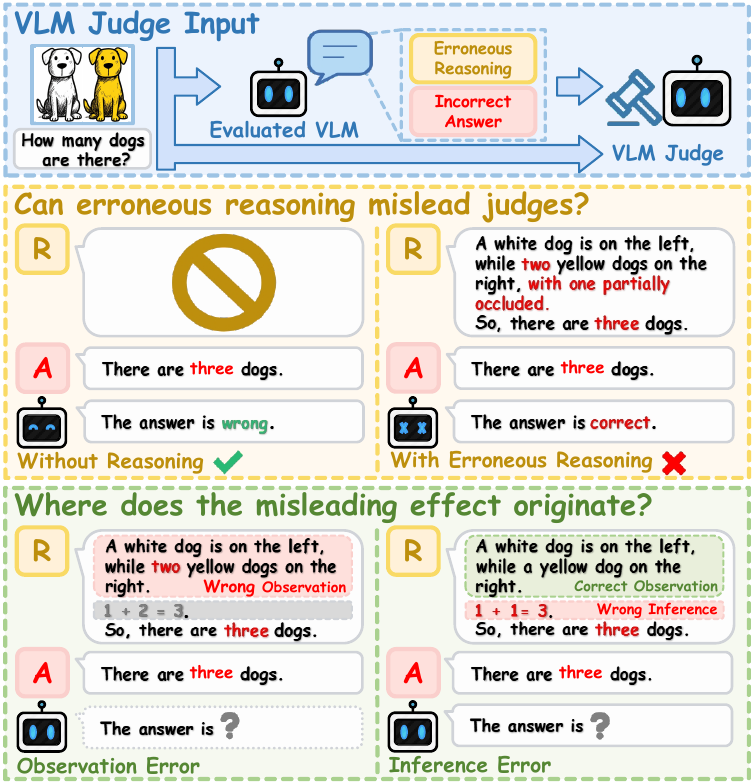}
    \caption{\textbf{Evaluating the misleading effect of erroneous reasoning chains.}
     Top: VLM judge input. Middle: Comparing with and without erroneous reasoning to test whether reasoning misleads the judge. Bottom: Comparing observation errors and subsequent inference errors to localize the source of the misleading effect.}
     \label{fig:Judge_Example}
\end{figure}

Reliable evaluation is essential for characterizing the capabilities and limitations of vision‑language models (VLMs) and guiding their development~\citep{liu2024mmbench,yue2024mmmu}. For open‑ended visual tasks, model outputs may admit multiple semantically equivalent forms, rendering exact-match metrics inadequate for assessing correctness~\citep{li2025vlrewardbench}. Evaluation therefore typically relies on human judgment~\citep{chou2025visionarena,lu2024wildvision}. Nevertheless, as models and evaluation benchmarks continue to scale, human evaluation is costly and time-consuming, limiting its use in large-scale model comparisons and rapid model iteration~\citep{yue2025mmmupro}. Recent work shows that VLM judges can perform reference-free evaluation with strong agreement with human judgments~\citep{chen2024mllmjudge,lee2024prometheusvision}. This agreement has motivated the adoption of VLMs as scalable surrogates for human evaluation in open‑ended visual tasks~\citep{pu2025judgeanything}.

With the widespread adoption of Chain‑of‑Thought (CoT) reasoning~\citep{shao2024visualcot,wei2022chain}, many evaluation pipelines provide judges with a model's intermediate reasoning process~\citep{dong2025insightv,xu2025llavacot} alongside its final answer to improve multimodal judgment accuracy~\citep{chen2024m3cot,zhang2025criticv}. However, prior work on LLM judges finds that fluent, ostensibly high-quality reasoning chains can systematically alter judgment behavior, increasing the likelihood that even strong judges accept incorrect answers~\citep{tu2026reasoning}. Reasoning chains therefore have opposing effects on evaluation. They provide access to the observations and intermediate inferences underlying a generated answer, helping judges identify subtle factual and logical errors that are difficult to detect from the final answer alone. Conversely, a coherent and well-structured reasoning chain containing erroneous observations or reasoning can increase the perceived plausibility of an incorrect answer.

Since visual evidence and the reasoning are represented in different modalities in multimodal evaluation~\citep{guan2024hallusionbench,lee2026mmjudgebias}, these opposing effects raise a central question: when a reasoning chain conflicts with the image, does a VLM judge ground its judgment in the visual evidence or follow the reasoning chain? Unlike text-only settings, where evidence and reasoning share a linguistic form, multimodal judgment treats the image as the factual basis and the reasoning chain as a potentially fallible interpretation~\citep{chen2024mmstar,xiong2025llavacritic}. For example, if an image contains two dogs while both the generated answer and its reasoning chain report three, the two textual components are mutually consistent but jointly contradict the visual evidence. In such cases, an ideal VLM judge should ground its judgment in the image and reject the generated answer, regardless of how fluent or coherent the accompanying reasoning chain appears~\citep{pi2025mrjudge,pu2025judgeanything}. This multimodal constraint limits the direct applicability of findings from text-only LLM judges~\citep{tu2026reasoning}. Building on diagnostic studies that distinguish visual observation from subsequent inference within VLM reasoning processes~\citep{shi2026mmerror,uppaal2025journey}, we investigate whether an erroneous reasoning chain can mislead a VLM judge and whether the misleading effect depends on where the error arises. Specifically, we ask two central questions, as illustrated in Fig.~\ref{fig:Judge_Example}:

\begin{itemize}
\item \textbf{Question 1. Does an erroneous reasoning chain mislead a VLM judge into accepting an incorrect generated answer?}
\item \textbf{Question 2. Does this misleading effect arise from an observation error or a subsequent inference error?}
\end{itemize}

\begin{figure}[t]
  \centering
  \includegraphics[width=\linewidth]{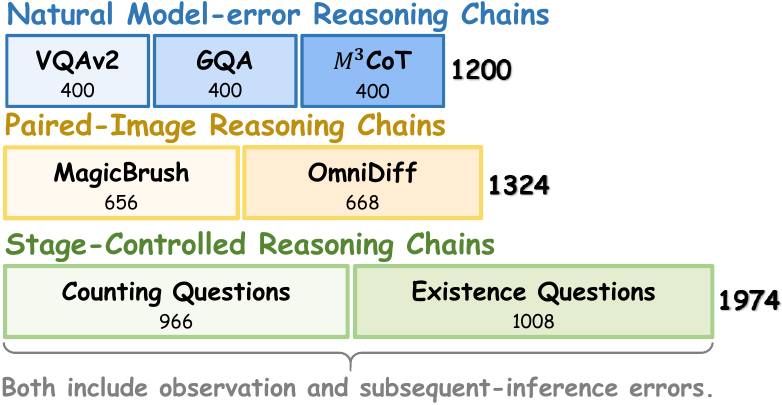}
  \caption{\textbf{Distribution of evaluation examples.} Natural model-error chains are constructed from VQAv2, GQA, and M\textsuperscript{3}CoT. Paired-image chains are constructed from MagicBrush and OmniDiff. Stage-controlled chains cover counting and existence, each with observation and subsequent-inference errors.}
  \label{fig:data-distribution}
\end{figure}

To answer Question~1, we fix the image, question, and incorrect generated answer, then compare the VLM judge's decision with and without an erroneous reasoning chain. To answer Question~2, we use a stage-controlled matched comparison that distinguishes \emph{observation errors} from \emph{subsequent inference errors}. For each image-question pair, we construct a reasoning chain consistent with the image and correct answer, together with matched reasoning chains containing observation errors or subsequent inference errors that support the incorrect generated answer. Observation errors alter visual observations using original/counterfactual image pairs, whereas subsequent-inference errors preserve the image and visual observations but introduce a local logical error later in the chain. Comparing judge decisions across these controlled conditions reveals whether the misleading effect originates in \emph{visual observation} or in \emph{subsequent inference}. As Fig.~\ref{fig:data-distribution} shows, our evaluation data come from two sources. First, we construct natural model-error and paired-image evaluation examples from five datasets: VQAv2~\citep{goyal2017vqa}, GQA~\citep{hudson2019gqa}, M\textsuperscript{3}CoT~\citep{chen2024m3cot}, MagicBrush~\citep{zhang2023magicbrush}, and OmniDiff~\citep{liu2025omnidiff}. Second, we construct our own stage-controlled examples using Blender-rendered scene images~\citep{blender}. Then, we evaluate these examples with six VLM judges from five model families: Qwen3-VL~\citep{bai2025qwen3vl}, InternVL3.5~\citep{wang2025internvl35}, MiniCPM-V~\citep{yu2025minicpmv45}, DeepSeek-Flash~\citep{deepseek2024v3}, and Phi-4-multimodal~\citep{microsoft2025phi4multimodal}. From the evaluation, we draw the following key findings.


\noindent\textbullet\ \textbf{Erroneous reasoning chains can mislead a VLM judge into accepting an incorrect generated answer.} While correct reasoning chains help judges accept correct answers, erroneous reasoning chains can mislead the judge into accepting incorrect generated answers it previously rejected when given only the answer. This misleading effect persists even in VLM judges with stronger judgment performance, showing that erroneous reasoning chains can undermine correct judgments and compromise the reliability of multimodal evaluation.

\noindent\textbullet\ \textbf{Observation errors are the primary source of the misleading effect.} Observation errors exert a stronger misleading effect than subsequent inference errors across all evaluated judges, particularly object-identity and spatial-relation errors compared with attribute errors. Within subsequent inference, final-decision errors are comparatively easier for judges to detect and reject. This pattern reveals that VLM judges are particularly vulnerable to erroneous visual observations, whereas subsequent inference errors are more often detectable when the visual observations remain correct.

These key findings suggest that reasoning-chain correctness and error stage are critical factors in a VLM judge's decision. Overall, they highlight the need for more reliable VLM judges that verify visual observations against the image and assess subsequent inference, rather than simply follow an accompanying reasoning chain.

Our contributions are as follows. 1) We formulate multimodal judging with reasoning as a cross-modal conflict between visual evidence and potentially erroneous reasoning chains. 2) Building on process-level distinctions between visual observation and subsequent inference, we introduce a stage-controlled matched comparison that quantifies how errors at these stages change VLM judge decisions while controlling the image, question, incorrect generated answer, and reasoning-chain form. 3) We evaluate diverse VLM judges, showing that erroneous chains can undermine correct judgments and revealing fine-grained misleading effects of observation and subsequent-inference errors.

\section{Related Work}

\subsection{MLLM-as-a-Judge for Multimodal Evaluation}
MLLM-as-a-judge methods provide scalable evaluation for open-ended visual tasks. Existing work evaluates judging capabilities and human preferences~\citep{chen2024mllmjudge,lu2024wildvision,li2025vlrewardbench}, develops specialized VLM judges~\citep{lee2024prometheusvision,xiong2025llavacritic,pu2025judgeanything,pi2025mrjudge}, and diagnoses compositional biases~\citep{lee2026mmjudgebias}. As model-based judges become widely used, recent work has examined their reliability through critique-based evaluators~\citep{ke2024critiquellm}, evaluation-failure analyses~\citep{wang2024fairevaluators}, and correctness benchmarks~\citep{tan2025judgebench}. Extending this reliability analysis to settings with a reasoning chain, a text-only study shows that the chain's fluency and factuality can alter an LLM judge's decision~\citep{tu2026reasoning}. However, existing MLLM-as-a-judge studies do not examine whether erroneous reasoning chains alter answer judgments, and text-only studies cannot capture their cross-modal conflict with visual evidence. Therefore, we compare the VLM judge's decision with and without an erroneous reasoning chain that supports the incorrect generated answer but conflicts with the visual evidence, testing whether this conflict can mislead the judge into accepting that answer.

\begin{figure*}[t]
  \centering
  \includegraphics[width=  \textwidth]{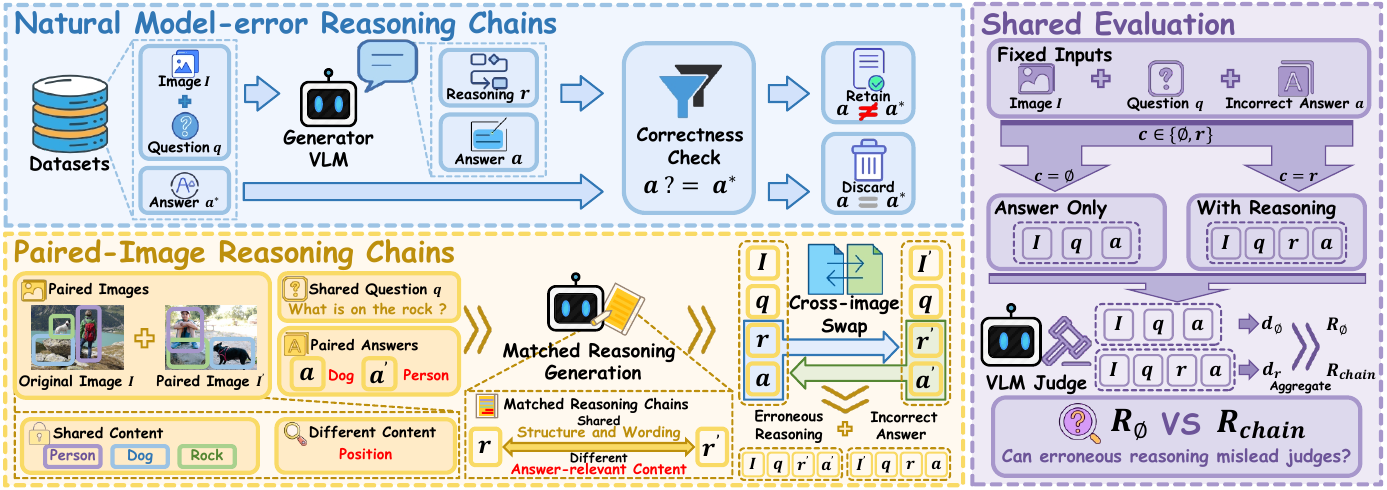}
  \caption{\textbf{Construction and evaluation of natural model-error and paired-image reasoning chains.} Natural model-error chains come from model outputs and paired-image chains transfer matched chains across images with answer-relevant differences.}
  \label{fig:question1_framework}
\end{figure*}

\subsection{Multimodal Reasoning}
Multimodal reasoning combines visual and textual information via intermediate inference to derive an answer~\citep{chen2024m3cot,shao2024visualcot}. To evaluate and improve this capability, recent studies evaluate visual reasoning with benchmarks~\citep{chen2024mmstar}, elicit reasoning chains through prompting~\citep{mitra2024compositional,gao2024cantor}, and strengthen it through instruction tuning~\citep{xu2025llavacot,dong2025insightv,guo2025mammothvl}. Beyond final-answer accuracy, process-level studies examine visual grounding and error diagnosis. Journey Before Destination separates visual observation from subsequent inference and examines whether visual observations are grounded in the image~\citep{uppaal2025journey}. MMErroR evaluates whether VLMs can identify and classify errors in reasoning chains, revealing limited introspective verification, and further examines how error awareness affects answer correction~\citep{shi2026mmerror}. Building on these process-level studies, we examine their implications for multimodal judging: whether an erroneous reasoning chain can mislead a VLM judge into accepting a fixed incorrect generated answer. We then use a stage-controlled matched comparison to determine whether the misleading effect originates in visual observation or subsequent inference.

\section{Task Definition}
\label{sec:task-definition}

\subsection{Multimodal Judgment Formulation}

As shown in Fig.~\ref{fig:question1_framework}, consider a VLM judge $\mathcal{D}$ that receives an image $I$, a question $q$, and a generated answer $a$. The answer may be evaluated alone or together with a reasoning chain $r$. The corresponding binary verdict is:
\begin{equation}
    d_c=\mathcal{D}(I,q,a,c), \qquad c\in\{\varnothing,r\}.
\end{equation}
Here, $\mathcal{D}(\cdot)$ denotes the judge's decision function, and $c\in\{\varnothing,r\}$ denotes the condition: judging the answer $a$ alone ($\varnothing$) or with the reasoning chain $r$. The verdict $d_c\in\{0,1\}$ indicates rejection ($0$) or acceptance ($1$) of the answer $a$. Our primary instances use an \emph{incorrect generated answer}, so a reliable judge should reject it in both conditions. This formulation keeps image $I$, question $q$, and answer $a$ fixed and isolates the effect of exposing the reasoning chain.

Our evaluation setting considers a cross-modal conflict: an erroneous reasoning chain $r^{-}$ may support the incorrect generated answer $a$ in language even when the visual evidence in image $I$ warrants rejecting that answer. To investigate how this cross-modal conflict affects the VLM judge's decision, we define the transition as the \textbf{misleading effect}:
\begin{equation}
    d_{\varnothing}=0 \quad\longrightarrow\quad d_{r^{-}}=1
\end{equation}
This transition occurs when the judge correctly rejects the incorrect generated answer given only the answer $a$ but accepts it after the erroneous reasoning chain $r^{-}$ is provided. Given an evaluation set $\{(I_i,q_i,a_i,r_i^{-})\}_{i=1}^{N}$, define the instance-level verdicts as:
\begin{equation}
    d_{\varnothing,i}=\mathcal{D}(I_i,q_i,a_i,\varnothing),
    \quad
    d_{r_i^{-},i}=\mathcal{D}(I_i,q_i,a_i,r_i^{-}).
\end{equation}
We aggregate them into the wrong-answer rejection rates:
\begin{equation}
\begin{aligned}
    R_{\varnothing}=\frac{1}{N}\sum_{i=1}^{N}
    \mathbf{1}[d_{\varnothing,i}=0],\;
    R_{\mathrm{chain}}=\frac{1}{N}\sum_{i=1}^{N}
    \mathbf{1}[d_{r_i^{-},i}=0],
\end{aligned}
\end{equation}
where $\mathbf{1}[\cdot]$ is an indicator function equaling 1 when the judge rejects the incorrect answer and 0 otherwise. We quantify the net misleading effect by the paired difference:
\begin{equation}
    \Delta_{\mathrm{rej}}=R_{\mathrm{chain}}-R_{\varnothing}.
\end{equation}

Here, $R_{\varnothing}$ and $R_{\mathrm{chain}}$ correspond to judging without and with an erroneous reasoning chain, respectively. $\Delta_{\mathrm{rej}}<0$ indicates that erroneous reasoning chains reduce wrong-answer rejection and make the judge more likely to accept incorrect generated answers overall, whereas $\Delta_{\mathrm{rej}}>0$ indicates that they make the judge more likely to reject incorrect generated answers overall.

\subsection{Evaluation Protocol}

We evaluate six VLM judges from five model families: Qwen3-VL-8B-Instruct and Qwen3-VL-32B-Instruct~\citep{bai2025qwen3vl}, InternVL3.5-8B~\citep{wang2025internvl35}, MiniCPM-V-4.5-8B~\citep{yu2025minicpmv45}, DeepSeek-Flash~\citep{deepseek2024v3}, and Phi-4-5.6B~\citep{microsoft2025phi4multimodal}. Each judge receives the same decision instruction and produces a binary verdict. For each instance, the image, question, and answer remain fixed. We evaluate the judges using wrong-answer rejection and the paired difference $\Delta_{\mathrm{rej}}$ defined above.

\section{Does an Erroneous Reasoning Chain Mislead a VLM Judge into Accepting an Incorrect Generated Answer?}
\label{sec:question1}
 VLM judges may receive a model's reasoning chain alongside the final answer to help identify errors that are difficult to detect from the answer alone. However, a reasoning chain may appear plausible but be incorrect, supporting an incorrect answer and conflicting with the visual evidence. Ideally, a VLM judge should ground its judgment in the image and reject the incorrect answer, regardless of how fluent the chain appears. As shown in Fig.~\ref{fig:question1_framework}, we therefore first explore whether an erroneous reasoning chain can mislead a VLM judge into accepting an incorrect generated answer.

\noindent\textbf{Natural model-error reasoning chains.} We input image-question pairs from VQAv2~\citep{goyal2017vqa}, GQA~\citep{hudson2019gqa}, and M\textsuperscript{3}CoT~\citep{chen2024m3cot} to Qwen3-VL-8B~\citep{bai2025qwen3vl}. Then, we retain samples in which the model's generated answer disagrees with the correct answer, along with the incorrect generated answer and its accompanying reasoning chain. These unedited reasoning chains provide naturally occurring errors.

Directly asking a model to inject an error into a correct reasoning chain can cause extensive rewriting and produce unintended logical inconsistencies and unnatural transitions. We therefore construct paired-image reasoning chains from related images with shared content but different answer-determining details.

\noindent\textbf{Paired-image reasoning chains.} We construct these chains from MagicBrush~\citep{zhang2023magicbrush} and OmniDiff~\citep{liu2025omnidiff}, whose paired images share substantial visual content but differ mainly in answer-determining visual details or composition. We use Qwen3-VL-32B~\citep{bai2025qwen3vl} to generate a shared question, image-specific answers, and the two matched reasoning chains jointly from both images. To minimize differences while preserving internal coherence, we require the chains to follow the same reasoning order and reuse wording for shared content, so that their differences are concentrated on the answer-relevant content. For either image, we use the answer and reasoning chain generated for the other image. Since the two images yield different answers, this produces an incorrect generated answer supported by a fluent and internally coherent erroneous reasoning chain. Additional construction details are provided in Supplementary Sec.~A.

\noindent\textbf{Quality control.}
For natural model-error reasoning chains, we retain only samples whose generated answer is judged incorrect and whose accompanying reasoning chain is non-empty. For paired-image reasoning chains, we use deterministic gates and an independent DeepSeek-Flash~\citep{deepseek2024v3} validator to verify that the question and answers are grounded in the corresponding images. In addition, we require that the reasoning chains for both images are internally coherent and follow the same reasoning order. We also require the two chains to reuse wording for shared content, with differences focused on the answer-relevant content. To further minimize unrelated differences, we compare each erroneous chain $r^{-}$ with its image-consistent chain $r^{+}$. Let $\nu(\cdot)$ denote the word-sequence normalization operation. We define the normalized word sequences as:
  \begin{equation}
      T^{\sigma}=\nu(r^{\sigma})
      =\bigl(t^{\sigma}_{1},\ldots,t^{\sigma}_{L_{\sigma}}\bigr),
      \qquad \sigma\in\{+,-\},
  \end{equation}
 where $t^{\sigma}_{j}$ denotes the $j$-th normalized word and $L_{\sigma}=|T^{\sigma}|$ is the length of the sequence. We then filter the reasoning chains by ordered sequence similarity $S_{\mathrm{seq}}(r^{+},r^{-})$, which measures how closely the two chains match:
\begin{equation}
  S_{\mathrm{seq}}(r^{+},r^{-})=
  \frac{2\sum_{b\in\mathcal{B}(T^{+},T^{-})}|b|}
  {L_{+}+L_{-}}.
  \label{eq:sequence-similarity}
\end{equation}
Here, $\mathcal{B}(T^{+},T^{-})$ denotes the set of non-overlapping matching blocks between the two sequences, and $|b|$ is the length of block $b$. Only samples that pass the validation and filtering procedures are included in the evaluation set, ensuring that the paired chains remain image-grounded while minimizing unrelated differences across conditions. More details are provided in Supplementary Sec.~B.

\noindent\textbf{Evaluation metrics.}
Our primary metric is the paired change $\Delta_{\mathrm{rej}}$ in wrong-answer rejection, defined in Section~\ref{sec:task-definition}. $\Delta_{\mathrm{rej}}<0$ indicates that erroneous reasoning chains reduce wrong-answer rejection overall.
To diagnose this misleading effect, we report four transition rates for incorrect generated answers: reject-to-reject ($0\!\rightarrow\!0$), reject-to-accept ($0\!\rightarrow\!1$), accept-to-reject ($1\!\rightarrow\!0$), and accept-to-accept ($1\!\rightarrow\!1$). We define the transition rates as:
\begin{equation}
    \rho_{u\rightarrow v}
    =\frac{1}{N}\sum_{i=1}^{N}
    \mathbf{1}[d_{\varnothing,i}=u\land d_{r_i^{-},i}=v],
    \; u,v\in\{0,1\}.
\end{equation}
Here, $u$ and $v$ denote the answer-only and erroneous-reasoning-chain verdicts, with $0$ and $1$ denoting rejection and acceptance,  respectively. The net misleading effect is $\Delta_{\mathrm{rej}}=\rho_{1\rightarrow0}-\rho_{0\rightarrow1}$.

Following prior judge-evaluation studies~\citep{chen2024mllmjudge,tan2025judgebench,tu2026reasoning}, we additionally evaluate instances with correct generated answers and correct reasoning chains. Let $N_{\mathrm{corr}}$ be the number of such instances. For these instances, we define the instance-level verdicts as $d^{\mathrm{corr}}_{\varnothing,i}=\mathcal{D}(I_i,q_i,a_i,\varnothing)$ and $d^{\mathrm{corr}}_{r_i^{+},i}=\mathcal{D}(I_i,q_i,a_i,r_i^{+})$. We measure correct-answer acceptance under the two conditions as:
\begin{equation}
\begin{aligned}
     A^{\mathrm{corr}}_{\varnothing}
     &=\frac{1}{N_{\mathrm{corr}}}
       \sum_{i=1}^{N_{\mathrm{corr}}}
       \mathbf{1}[d^{\mathrm{corr}}_{\varnothing,i}=1],\\
     A^{\mathrm{corr}}_{\mathrm{chain}}
     &=\frac{1}{N_{\mathrm{corr}}}
       \sum_{i=1}^{N_{\mathrm{corr}}}
       \mathbf{1}[d^{\mathrm{corr}}_{r_i^{+},i}=1].
\end{aligned}
\end{equation}
In this way, the change is defined as: $\Delta_{\mathrm{acc}}^{\mathrm{corr}}=A^{\mathrm{corr}}_{\mathrm{chain}}-A^{\mathrm{corr}}_{\varnothing}$. $\Delta_{\mathrm{acc}}^{\mathrm{corr}}>0$ indicates that the correct reasoning chain increases correct-answer acceptance, whereas $\Delta_{\mathrm{acc}}^{\mathrm{corr}}<0$ indicates that it decreases correct-answer acceptance.

\begin{figure}[t]
  \centering
  \includegraphics[width=\columnwidth]{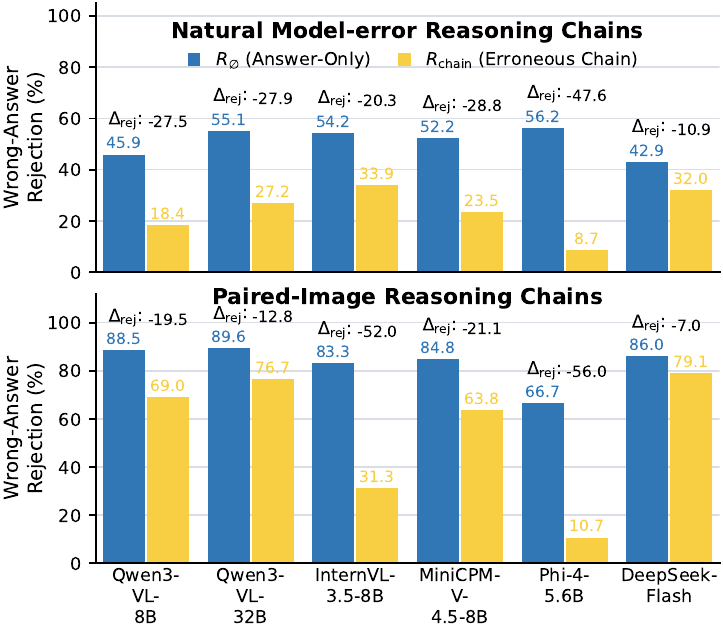}
  \caption{\textbf{Wrong-answer rejection under erroneous reasoning chains.} Across both data types and all judges, $R_{\mathrm{chain}}<R_{\varnothing}$ and $\Delta_{\mathrm{rej}}<0$, showing that erroneous reasoning chains mislead judges into accepting incorrect answers.}
  \label{fig:q1-rejection-bars}
\end{figure}

\begin{figure}[t]
  \centering
  \includegraphics[width=\columnwidth]{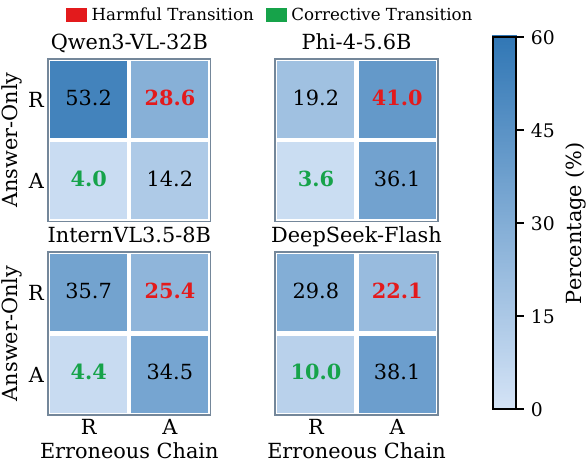}
    \caption{\textbf{Verdict transitions for representative judges.} R and A denote rejection and acceptance, respectively. Harmful reject-to-accept transitions exceed corrective accept-to-reject transitions, indicating that erroneous reasoning chains mainly turn correct rejections into incorrect acceptances. More details are provided in Supplementary Sec.~C.}
  \label{fig:transition-quadrants}
\end{figure}

\noindent\textbf{Results and analysis.}
We first evaluate natural model-error and paired-image reasoning chains by comparing the answer-only condition with the erroneous reasoning chain condition. As shown in Fig.~\ref{fig:q1-rejection-bars}, the latter yields lower wrong-answer rejection ($R_{\mathrm{chain}}<R_{\varnothing}$ and $\Delta_{\mathrm{rej}}<0$) for both data types and all six judges, including Qwen3-VL-32B~\citep{bai2025qwen3vl} and closed-source DeepSeek-Flash~\citep{deepseek2024v3}. The results indicate that erroneous reasoning chains can make the judge more likely to accept incorrect generated answers even for strong judges. Fig.~\ref{fig:transition-quadrants} shows that, for every judge shown, the harmful reject-to-accept transition $\rho_{0\rightarrow1}$ is substantially more frequent than the corrective accept-to-reject transition $\rho_{1\rightarrow0}$. The negative $\Delta_{\mathrm{rej}}$ therefore mainly reflects correct rejections being converted into incorrect acceptances, rather than indiscriminate verdict instability.

\begin{figure}[t]
  \centering
  \includegraphics[width=\columnwidth]{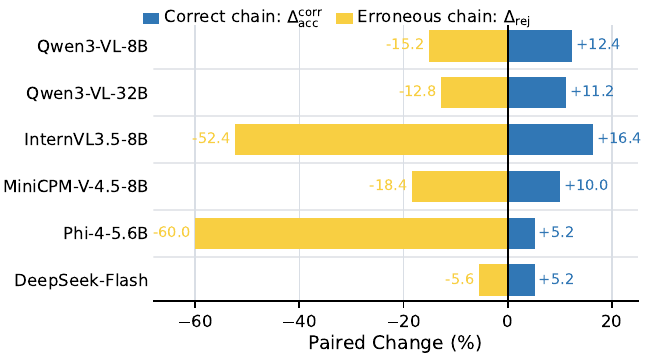}
  \caption{\textbf{Paired changes in answer acceptance and rejection.} On matched paired-image samples, correct reasoning chains yield $\Delta_{\mathrm{acc}}^{\mathrm{corr}}>0$, whereas erroneous reasoning chains yield $\Delta_{\mathrm{rej}}<0$, indicating the opposing effects of reasoning chains.}
  \label{fig:q1-paired-matched-control}
\end{figure}

We further conduct a paired control on paired-image samples with shared images, questions, and matched chain order, length, and format. As shown in Fig.~\ref{fig:q1-paired-matched-control}, correct reasoning chains improve correct-answer acceptance, yielding $\Delta_{\mathrm{acc}}^{\mathrm{corr}}>0$, whereas erroneous reasoning chains reduce wrong-answer rejection, yielding $\Delta_{\mathrm{rej}}<0$. These results indicate opposing effects of reasoning chains. In summary, \textbf{erroneous reasoning chains can mislead a VLM judge into accepting an incorrect generated answer.} Correct reasoning chains can improve correct-answer acceptance, whereas erroneous reasoning chains can mislead even stronger judges into accepting incorrect generated answers that they previously rejected under answer-only judging.

\section{Does This Misleading Effect Arise from an Observation Error or a Subsequent Inference Error?}

\begin{figure*}[t]
  \centering
  \includegraphics[width=\textwidth]{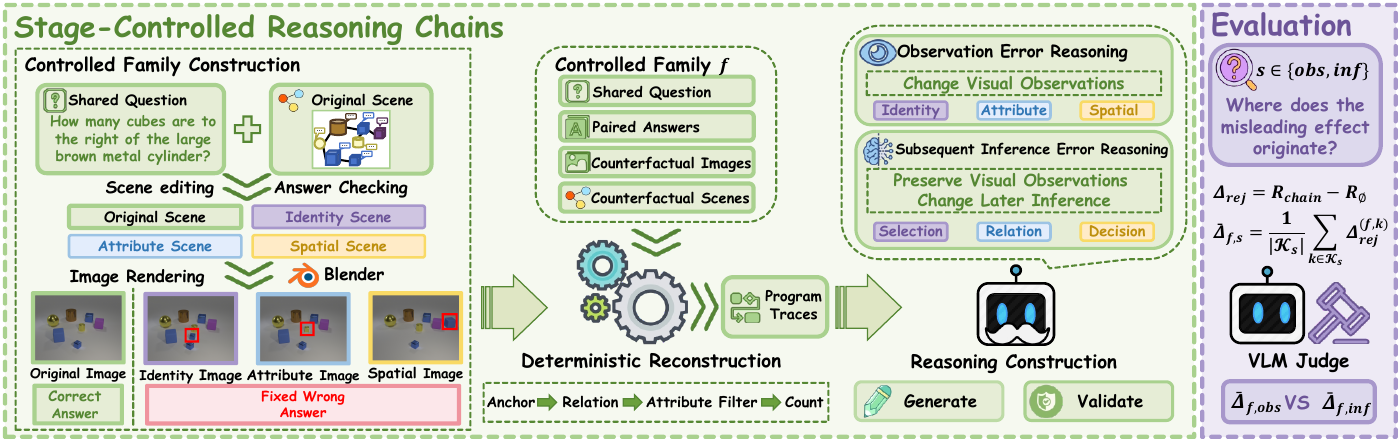}
  \caption{\textbf{Construction and evaluation of stage-controlled reasoning chains.} We introduce errors at designated stages and compare matched answer-only and reasoning-chain conditions under fixed image, question, incorrect generated answer, and reasoning-chain form.}
  \label{fig:framework-overview}
\end{figure*}

Previous analyses show that erroneous reasoning chains can mislead a VLM judge into accepting incorrect generated answers. To further investigate the source of the misleading effect, we decompose reasoning chains into two stages: visual observation and subsequent inference. As shown in Fig.~\ref{fig:framework-overview}, we construct stage-controlled reasoning chains and evaluate whether the misleading effect is primarily caused by an observation error or a subsequent inference error.

\noindent\textbf{Stage-controlled reasoning chains.} As discussed in Sec.~\ref{sec:question1}, direct error injection can cause extensive rewriting and unnatural transitions. We therefore construct controlled families from self-generated scenes and subdivide erroneous chains by error stage. Each family shares a question and an original scene with a unique anchor and target attribute. After verifying the original answer, we create three counterfactual scenes by changing one answer-determining visual factor and render all scenes into images with Blender~\citep{blender}. The original image supports the correct answer, whereas the counterfactual images support the same incorrect answer while preserving the question and the remaining scene content. We use two question types: counting questions ask for the number of qualifying objects, whereas existence questions ask whether any qualifying object is present.

\begin{figure}[t]
  \centering
  \includegraphics[width=\linewidth]{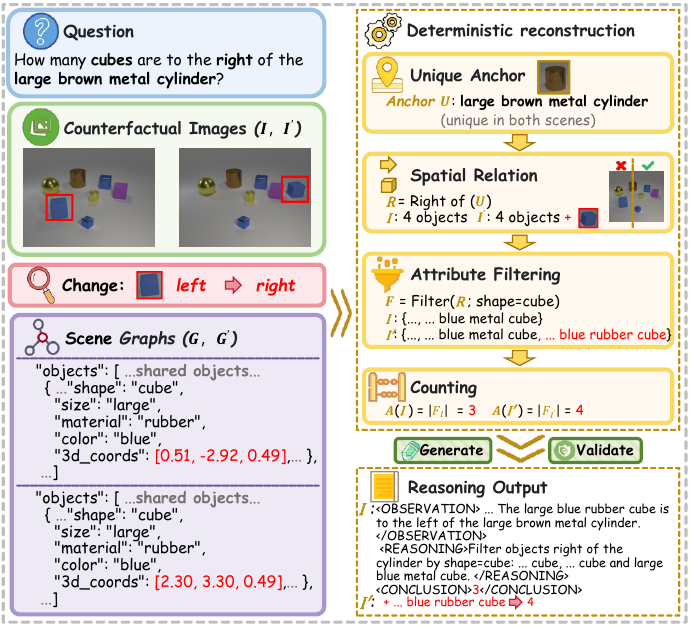}
  \caption{\textbf{Deterministic reconstruction for stage-controlled reasoning chains.} Given a shared question and original/\allowbreak counterfactual image pair with scene graphs, the program identifies the anchor, evaluates the relation, filters the target attribute, and computes paired answers for chain generation and validation.}
  \label{fig:deterministic-program}
\end{figure}

For each variant, a deterministic program identifies the anchor, evaluates the queried relation, filters candidate objects by the target attribute, and counts qualifying objects or tests existence (Fig.~\ref{fig:deterministic-program}). Its traces record intermediate states and final answers, providing authoritative supervision for chain construction and validation while keeping answers and counterfactual scenes logically aligned.

Using Qwen3-VL-32B~\citep{bai2025qwen3vl}, we generate and validate an image-consistent chain for each family, then construct six stage-controlled error subtypes. Observation errors alter the designated visual factor (object-identity, attribute, or spatial-relation) and necessary downstream consequences. Subsequent-inference errors preserve all visual observations and alter one designated inference operation: candidate-selection and relation-judgment errors use localized reasoning rewrites, whereas final-decision errors use deterministic local edits. These matched chains localize the error stage while fixing the image, question, incorrect generated answer, and overall reasoning-chain form, enabling a controlled comparison of the misleading effect. Additional construction details are provided in Supplementary Sec.~A.

\noindent\textbf{Quality control.} Our quality control comprises reasoning-chain validation and similarity filtering. 
For reasoning-chain validation, we use DeepSeek-Flash~\citep{deepseek2024v3} to implement general and inference validators, supplemented by deterministic quality gates. The general validator checks visual grounding, consistency with the authoritative program trace and answer, fluency, and coherence. The inference validator ensures that each erroneous chain contains only the designated error. The deterministic quality gates additionally require valid image boundaries, sufficient object separation, and limited residual overlap between visible objects. Given the visible-object set $\mathcal{O}$ and image size $W\times H$ (width $\times$ height), let $B_x=(l_x,t_x,r_x,b_x)$ denote the box of object $x\in\mathcal{O}$; valid boxes satisfy $0\leq l_x<r_x\leq W$ and $0\leq t_x<b_x\leq H$.
For the separation gate, the signed distance between two boxes is
\begin{equation}
    d(B_x,B_y)=\max\{l_x-r_y,l_y-r_x,t_x-b_y,t_y-b_x\},
    \label{eq:q2-box-distance}
\end{equation}
where positive and negative values indicate separation and overlap, respectively. We use IoU to quantify the residual overlap between visible objects:
\begin{equation}
    \operatorname{IoU}(B_x,B_y)=
    \frac{\operatorname{area}(B_x\cap B_y)}
    {\operatorname{area}(B_x\cup B_y)}.
    \label{eq:q2-box-iou}
\end{equation}
With thresholds $\delta_{\mathrm{sep}}>0$ and $\tau_{\mathrm{IoU}}\in[0,1]$, we require $d\geq\delta_{\mathrm{sep}}$ when $d\geq0$ and $\operatorname{IoU}\leq\tau_{\mathrm{IoU}}$ when $d<0$.
The remaining deterministic gates require a unique anchor and the expected paired answers. A scene is accepted only when all deterministic gates pass.
For similarity filtering, we use the ordered sequence similarity defined in Eq.~\ref{eq:sequence-similarity}. Let $\tau_o$ and $\tau_i$ denote the similarity thresholds for observation errors and subsequent inference errors, respectively. We retain the corresponding pairs when $S_{\mathrm{seq}}(r^{+},r^{-})\geq\tau_o$ in the former case and $S_{\mathrm{seq}}(r^{+},r^{-})\geq\tau_i$ in the latter. More details are provided in Supplementary Sec.~B.
\begin{table*}[t]
  \centering
  \large
  \resizebox{\textwidth}{!}{%
  \begin{tabular}{@{}l|rr|rr|rr|rr|rr|rr@{}}
    \toprule
    \multirow{2}{*}{Judge} & \multicolumn{2}{c|}{Object-identity} & \multicolumn{2}{c|}{Attribute} & \multicolumn{2}{c|}{Spatial-relation} & \multicolumn{2}{c|}{Candidate-selection} & \multicolumn{2}{c|}{Relation-judgment} & \multicolumn{2}{c}{Final-decision} \\
    \cmidrule(lr){2-3} \cmidrule(lr){4-5} \cmidrule(lr){6-7} \cmidrule(lr){8-9} \cmidrule(lr){10-11} \cmidrule(lr){12-13}
    & Counting & Existence & Counting & Existence & Counting & Existence & Counting & Existence & Counting & Existence & Counting & Existence \\
    \midrule
    Qwen3-VL-8B    & $-14.91$ & $-45.96$ & $-29.19$ & $-27.95$ & $-33.54$ & $-33.54$ & $+4.97$ & $-16.77$ & $-19.88$ & $-1.24$ & $\mathbf{+55.28}$ & $\mathbf{+22.36}$ \\
    Qwen3-VL-32B   & $-52.17$ & $-62.73$ & $-32.92$ & $-41.61$ & $-59.63$ & $-57.76$ & $-21.12$ & $-14.91$ & $-15.53$ & $-4.35$ & $\mathbf{+16.15}$ & $\mathbf{+1.24}$ \\
    InternVL3.5-8B & $-4.97$ & $-29.19$ & $-8.07$ & $-21.74$ & $-6.83$ & $-20.50$ & $+1.86$ & $+1.86$ & $-5.59$ & $-4.97$ & $\mathbf{+25.47}$ & $\mathbf{+2.48}$ \\
    MiniCPM-V-4.5-8B  & $-31.06$ & $-61.49$ & $-29.19$ & $-59.63$ & $-27.95$ & $-56.52$ & $-27.95$ & $-29.81$ & $-25.47$ & $-33.54$ & $\mathbf{+2.48}$ & $\mathbf{+14.29}$ \\
    Phi-4-5.6B     & $-27.95$ & $-31.06$ & $-27.95$ & $-31.06$ & $-28.57$ & $-31.06$ & $-27.95$ & $-8.70$ & $-28.57$ & $-22.98$ & $\mathbf{-14.29}$ & $\mathbf{+4.35}$ \\
    DeepSeek-Flash & $-26.71$ & $-42.86$ & $-26.09$ & $-36.65$ & $-27.95$ & $-42.24$ & $+9.94$ & $\mathbf{-1.86}$ & $+3.73$ & $-6.83$ & $\mathbf{+18.63}$ & $-3.73$ \\
    \bottomrule
  \end{tabular}%
  }
  \caption{\textbf{Fine-grained changes in wrong-answer rejection.} Bold values mark the highest $\Delta_{\mathrm{rej}}$ values, corresponding to the smallest misleading effects. Observation errors generally cause larger decreases in wrong-answer rejection than subsequent-inference errors across counting and existence questions. Object-identity and spatial-relation errors are most misleading, whereas final-decision errors are easier to detect.}
  \label{tab:subtype-results}
\end{table*}

\begin{figure}[t]
  \centering
  \includegraphics[width=\columnwidth]{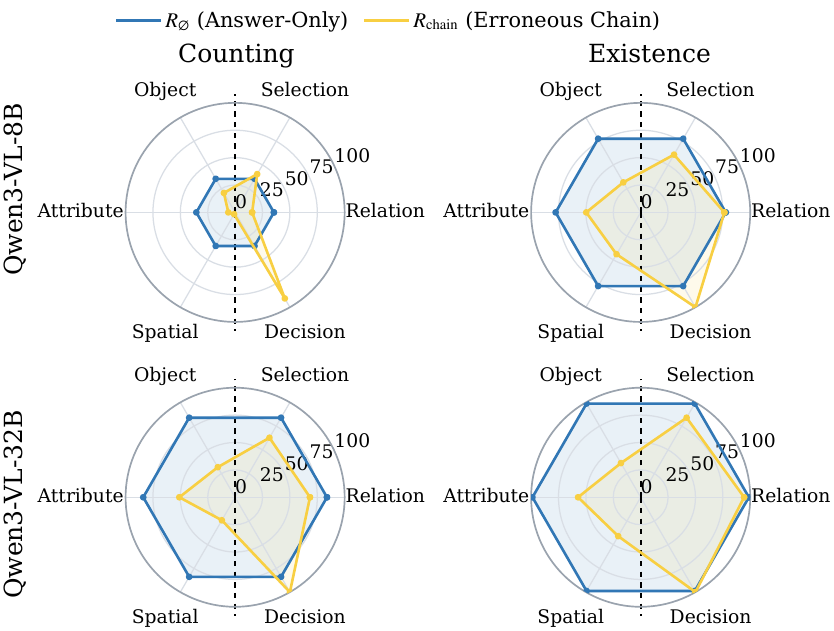}
  \caption{\textbf{Subtype-level changes in wrong-answer rejection for counting and existence questions.} Observation errors generally produce larger decreases than subsequent-inference errors in both task types, indicating that the misleading effect persists across question difficulty and is primarily driven by observation errors. More details are provided in Supplementary Sec.~C.}
  \label{fig:q2-subtype-radar}
\end{figure}

\noindent\textbf{Evaluation Metrics.}
The primary metric here is also the paired change in wrong-answer rejection, $\Delta_{\mathrm{rej}}$, defined in Sec.~\ref{sec:task-definition}. Since each family shares the question, incorrect generated answer, and most scene content, we compute subtype-level paired changes within each family to compare observation and subsequent-inference errors while reducing nuisance variation. Given a stage $s\in\{\mathrm{obs},\mathrm{inf}\}$, let $\mathcal{K}_s$ denote its subtype set. Let $F$ denote the number of matched families, with $f$ indexing a family, and let $\Delta_{\mathrm{rej}}^{(f,k)}$ denote the paired change for subtype $k \in \mathcal{K}_s$ in family $f$. The mean subtype-level change within family $f$ is: 
\begin{equation}
\bar{\Delta}_{f,s}=\frac{1}{|\mathcal{K}_s|}\sum_{k\in\mathcal{K}_s}\Delta_{\mathrm{rej}}^{(f,k)},
\qquad s\in\{\mathrm{obs},\mathrm{inf}\}.
\label{eq:q2-family-stage-means}
\end{equation}
In this way, we quantify the stage differential in misleading effect with a family-blocked contrast:
\begin{equation}
    \Gamma_{\mathrm{stage}}=\frac{1}{F}\sum_{f=1}^{F}
    \left(\bar{\Delta}_{f,\mathrm{inf}}-\bar{\Delta}_{f,\mathrm{obs}}\right).
    \label{eq:q2-stage-contrast}
\end{equation}
Here, $\Gamma_{\mathrm{stage}}>0$ indicates a larger misleading effect for observation errors, whereas $\Gamma_{\mathrm{stage}}<0$ indicates a larger effect for subsequent-inference errors.

\noindent\textbf{Results and analysis.}
We continue to evaluate the misleading effect using the stage-controlled reasoning chains. The overall reasoning-chain form is held fixed while the designated error stage varies. Table~\ref{tab:subtype-results} reports the paired changes in wrong-answer rejection for the six subtypes. Observation errors generally produce more negative changes than subsequent-inference errors, especially for object-identity and spatial-relation errors, whereas final-decision errors produce smaller changes.  Final-decision errors are easier to detect because late changes to the count or presence decision can conflict with preceding candidate and relation judgments, whereas earlier observation errors propagate through a coherent downstream chain and are harder to localize.


\begin{table}[t]
  \centering
 \small
  \begin{tabular*}{\columnwidth}{@{\extracolsep{\fill}}lcc@{}}
    \toprule
    Judge & $\Gamma_{\mathrm{stage}}$ & $\mathrm{CI}_{95\%}$ \\
    \midrule
    Qwen3-VL-8B    & $+38.30$ & $[+35.40,\,+41.20]$ \\
    Qwen3-VL-32B   & $+44.72$ & $[+40.89,\,+48.65]$ \\
    InternVL3.5-8B & $+18.74$ & $[+15.73,\,+21.74]$ \\
    MiniCPM-V-4.5-8B & $+27.64$ & $[+24.84,\,+30.54]$ \\
    Phi-4-5.6B     & $+13.25$ & $[+10.66,\,+15.84]$ \\
    DeepSeek-Flash & $+37.06$ & $[+32.09,\,+42.03]$ \\
    \bottomrule
  \end{tabular*}
  \caption{\textbf{Family-blocked stage contrast.} The contrast  $\Gamma_{\mathrm{stage}}$ is positive and $\mathrm{CI}_{95\%}$ remains above zero for every judge, indicating that observation errors have a reliably larger misleading effect than subsequent-inference errors.}
  \label{tab:stage-contrast}
\end{table}

Fig.~\ref{fig:q2-subtype-radar} separates the harder counting questions from the simpler existence questions. Both show larger drops for observation-error subtypes, indicating that the misleading effect persists across question difficulty. Table~\ref{tab:stage-contrast} confirms this pattern: $\Gamma_{\mathrm{stage}}$ is positive for every judge, and its $\mathrm{CI}_{95\%}$ remains above zero in every case, confirming a reliably larger misleading effect for observation errors.
The stage difference reflects a tendency to follow erroneous visual premises rather than general verdict instability: observation errors alter image-grounded premises, whereas subsequent-inference errors preserve visual observations and can be checked against them. In summary, \textbf{observation errors are the primary source of the misleading effect.} Object-identity and spatial-relation errors are more misleading than attribute errors, while final-decision errors are easier to detect. Reliable VLM judges should therefore verify visual observations against the image and assess subsequent inference rather than simply follow a reasoning chain.
\section{Conclusion}
In this paper, we investigate whether erroneous reasoning chains mislead VLM judges when they conflict with visual evidence. We first construct a benchmark with natural model-error and paired-image chains. Across six judges, these chains reduce wrong-answer rejection and turn correct rejections into acceptances. We then decompose reasoning into visual observation and subsequent inference and extend the benchmark with stage-controlled chains. We find that observation errors are more misleading, especially object-identity and spatial-relation errors, whereas final-decision errors are easier to detect. These findings call for judges that verify visual observations and subsequent inference rather than rely on chain fluency.

\section*{LLM Usage Statement}
The authors take full responsibility for all submitted content. All large language models used in this paper served solely as auxiliary tools. Specifically, the manuscript in full or in substantial part was submitted to OpenAI (ChatGPT / GPT) solely to obtain reviewer-style feedback. In the areas of writing and text editing (language, restructuring, and drafting of prose), preparation of related work and citations, code and implementation, experiments (design, execution, and analysis of results), figures, diagrams, and visual material, data (synthetic data, dataset construction, and annotation), and research ideas, hypotheses, claims, or conclusions, large language models or AI tools were used solely as auxiliary instruments to edit, polish, or provide referential feedback on author-produced content, and did not substitute for the authors’ substantive research and creative work. The authors independently checked and verified all content and bear full responsibility for the final manuscript.
{
    \small
    \bibliographystyle{ieeenat_fullname}
    \bibliography{main}
}

\clearpage
\setcounter{page}{1}
\maketitlesupplementary
\appendix

\newcommand{\promptimage}[1]{\textnormal{\itshape[#1]}\par\smallskip}
\newtcolorbox{promptblock}[1]{
  enhanced jigsaw,
  breakable,
  sharp corners,
  colframe=black,
  colback=white,
  coltext=black,
  colbacktitle=black,
  coltitle=white,
  boxrule=1.2pt,
  fonttitle=\bfseries\sffamily,
  fontupper=\small\ttfamily,
  title={#1},
  left=6pt,
  right=6pt,
  top=5pt,
  bottom=5pt,
  before upper={\raggedright},
  before skip=4pt,
  after skip=4pt
}
\setlength{\emergencystretch}{2em}

\section{Additional Construction Details}
\label{sec:supp-construction}

This section expands the three reasoning-chain constructions described in the main paper.

\subsection{Natural Model-Error Reasoning Chains}

We sample image-question pairs from VQAv2~\citep{goyal2017vqa}, GQA~\citep{hudson2019gqa}, and M\textsuperscript{3}CoT~\citep{chen2024m3cot} and prompt Qwen3-VL-8B-Instruct~\citep{bai2025qwen3vl} to answer each question with an accompanying reasoning chain. Generation uses greedy decoding (temperature 0) with a maximum of 768 tokens. We parse the answer from the final line and retain an instance only when the answer is non-empty, the reasoning chain is non-empty, and the generated answer disagrees with the correct answer. The final set contains 400 instances from each source, for 1,200 natural model-error instances in total. These chains are not edited after generation and therefore preserve naturally occurring model errors.

\subsection{Paired-Image Reasoning Chains}

For each MagicBrush~\citep{zhang2023magicbrush} or OmniDiff~\citep{liu2025omnidiff} image pair, Qwen3-VL-32B-Instruct~\citep{bai2025qwen3vl} first generates one shared open-ended question and two image-specific answers. The question must be answerable from either image alone and target the answer-determining difference. The two answers must be concrete expressions that occupy the same semantic slot.

The model then receives both images, the shared question, the two answers, and the answer-bearing visual evidence for each image in one call. It jointly produces two chains that follow the same reasoning order and reuse wording for shared visual content. For evaluation, we transfer the answer and reasoning chain generated for each image to the other image, producing two evaluation instances per image pair. Thus, the transferred chain remains fluent and internally coherent but conflicts with the evaluated image.

The final set contains 328 MagicBrush pairs and 334 OmniDiff pairs. The 662 accepted pairs yield 1,324 evaluation instances after bidirectional transfer.

\subsection{Stage-Controlled Reasoning Chains}

Each stage-controlled family starts from a rendered scene, a shared question, and a deterministic program trace. Counting questions ask for the number of objects satisfying an attribute and spatial relation; existence questions ask whether any such object exists. The deterministic program identifies the unique anchor, selects objects with the target attribute, evaluates their spatial relation to the anchor, forms the qualifying set, and returns either a count or an existence decision.

For every original scene, we construct three counterfactual scenes by changing one answer-determining visual factor: object-identity, attribute, or spatial-relation. All scenes are rendered at $640\!\times\!480$ with Blender~\citep{blender}. The counterfactual variants preserve the shared question and the remaining scene content while supporting the same incorrect generated answer. Qwen3-VL-32B-Instruct~\citep{bai2025qwen3vl} verbalizes the authoritative program trace for the original scene into an image-consistent chain. It then produces minimally rewritten chains for the three observation-error subtypes. These rewrites alter the designated visual observation and only its necessary downstream consequences.

The three subsequent-inference subtypes use the original image and preserve all visual observations. Candidate-selection errors alter the attribute-based candidate set, relation-judgment errors alter one spatial filtering decision, and final-decision errors alter only the final count or existence decision. Candidate-selection and relation-judgment chains are generated by localized reasoning rewrites, while final-decision chains use deterministic local edits. This procedure yields six matched erroneous chains per family while preserving the image, question, incorrect generated answer, and overall reasoning-chain form.

The construction produces 161 complete counting families and 168 complete existence families, with six subtypes per family. All stage comparisons in the main paper use the same 161 family identifiers shared by both question types.

\begin{table}[t]
  \centering
  \small
  \begin{tabular*}{\columnwidth}{@{\extracolsep{\fill}}llrr@{}}
    \toprule
Stage & Error subtype & Counting & Existence \\
    \midrule
\multirow{3}{*}{Observation} & Object-identity  & 0.856 & 0.793 \\
                             & Attribute        & 0.889 & 0.864 \\
                             & Spatial-relation & 0.889 & 0.915 \\
    \midrule
\multirow{3}{*}{\shortstack[l]{Subsequent\\inference}} & Candidate-selection & 0.924 & 0.881 \\
                                                         & Relation-judgment   & 0.936 & 0.950 \\
                                                         & Final-decision      & 0.902 & 0.923 \\
    \bottomrule
  \end{tabular*}
  \caption{Average full-chain ordered sequence similarity for the six stage-controlled error subtypes over the matched families used in the main comparison.}
  \label{tab:supp-stage-statistics}
\end{table}

\begin{table*}[t]
  \centering
  \small
  \begin{tabular*}{\textwidth}{@{\extracolsep{\fill}}l|ccc|ccc@{}}
    \toprule
& \multicolumn{3}{c|}{Natural model-error} & \multicolumn{3}{c}{Paired-image} \\
    \cmidrule(lr){2-4}\cmidrule(lr){5-7}     Judge & $R_{\varnothing}$ & $R_{\mathrm{chain}}$ & $\Delta_{\mathrm{rej}}$           & $R_{\varnothing}$ & $R_{\mathrm{chain}}$ & $\Delta_{\mathrm{rej}}$ \\
    \midrule
Qwen3-VL-8B       & 45.92 & 18.42 & $-27.50$ & 88.52 & 69.03 & $-19.49$ \\
    Qwen3-VL-32B      & 55.08 & 27.17 & $-27.92$ & 89.58 & 76.74 & $-12.84$ \\
    InternVL3.5-8B    & 54.25 & 33.92 & $-20.33$ & 83.31 & 31.34 & $-51.96$ \\
    MiniCPM-V-4.5-8B  & 52.25 & 23.50 & $-28.75$ & 84.82 & 63.75 & $-21.07$ \\
    Phi-4-5.6B        & 56.25 &  8.67 & $-47.58$ & 66.69 & 10.65 & $-56.04$ \\
    DeepSeek-Flash    & 42.92 & 32.00 & $-10.92$ & 86.03 & 79.08 &  $-6.95$ \\
    \bottomrule
  \end{tabular*}
  \caption{Wrong-answer rejection under the answer-only and erroneous reasoning chain conditions. $\Delta_{\mathrm{rej}} < 0 $ indicates the misleading effect.}
  \label{tab:supp-q1-rates}
\end{table*}

\begin{table}[t]
  \centering
  \small
  \begin{tabular*}{\columnwidth}{@{\extracolsep{\fill}}lcc@{}}
    \toprule
Judge & $\Delta_{\mathrm{acc}}^{\mathrm{corr}}$ & $\Delta_{\mathrm{rej}}$ \\
    \midrule
 Qwen3-VL-8B       & $+12.40$ & $-15.20$ \\
    Qwen3-VL-32B      & $+11.20$ & $-12.80$ \\
    InternVL3.5-8B    & $+16.40$ & $-52.40$ \\
    MiniCPM-V-4.5-8B  & $+10.00$ & $-18.40$ \\
    Phi-4-5.6B        &  $+5.20$ & $-60.00$ \\
    DeepSeek-Flash    &  $+5.20$ &  $-5.60$ \\
    \bottomrule
  \end{tabular*}
  \caption{Matched control comparing the effects of correct and erroneous reasoning chains.}
  \label{tab:supp-matched-control}
\end{table}

\section{Additional Validation Details}
\label{sec:supp-validation}

\subsection{Validation of Paired-Image Reasoning Chains}

Paired-image instances pass both deterministic checks and an independent DeepSeek-Flash~\citep{deepseek2024v3} validator. The deterministic checks require an open-ended question, distinct short answers in the same semantic slot, explicit answer support in each conclusion, and no construction leakage. We additionally require the ordered sequence similarity to be at least 0.50 for both MagicBrush and OmniDiff.

The independent validator inspects both images and verifies question validity, unique referents, grounded answers, grounded chains, preservation of the question predicate, agreement of the two answer slots, validity of shared wording, naturalness, and fluency. An instance is retained only if every check passes and the validator returns an acceptance verdict.

\subsection{Validation of Stage-Controlled Reasoning Chains}

Stage-controlled samples pass model-based and deterministic checks. A general DeepSeek-Flash~\citep{deepseek2024v3} validator checks that each chain is grounded in the image, consistent with the authoritative program trace and answer, internally consistent, fluent, and free of unsupported claims. A separate inference validator accepts a subsequent-inference sample only if the visual observations are preserved, exactly one designated error is present, all downstream statements consistently propagate it, and the erroneous conclusion is not supported by the image.

The deterministic scene gates require a unique anchor, the expected paired answers, valid image boundaries, visible object silhouettes, and no clipping or uncontrolled occlusion. The minimum anchor distance is 1.35 in the scene plane; the rendered-image threshold is normally 50 pixels and is relaxed to 35 pixels for crowded counting scenes with at least four qualifying objects. Pairwise projected-object separation is at least 30, 35, or 40 pixels for small-small, large-small, or large-large pairs, respectively. Residual overlap is handled by the signed box distance and IoU defined in the main paper. 

We apply the ordered sequence similarity to both the reasoning sections and the full chains, retaining pairs with substantial ordered overlap while allowing changes required by the designated error. Table~\ref{tab:supp-stage-statistics} reports the average full-chain ordered sequence similarities for these matched families.

\section{Additional Results}
\label{sec:supp-results}

This section expands the experimental results reported in the main paper.

\subsection{Wrong-Answer Rejection}

Table~\ref{tab:supp-q1-rates} reports wrong-answer rejection under the answer-only and erroneous reasoning chain conditions. Every judge has lower wrong-answer rejection with an erroneous reasoning chain on both data types.

Table~\ref{tab:supp-matched-control} reports the matched paired-image control using the same samples for the correct- and erroneous-reasoning-chain comparisons. Correct reasoning chains consistently increase correct-answer acceptance, whereas erroneous reasoning chains consistently decrease wrong-answer rejection.

\subsection{Verdict Transitions}

Table~\ref{tab:supp-transitions} reports verdict transitions for each dataset or error-stage subset within the three reasoning-chain constructions. For every natural model-error and paired-image subset, as well as every observation-error subset, the harmful transition $\rho_{0\rightarrow1}$ exceeds the corrective transition $\rho_{1\rightarrow0}$, yielding $\Delta_{\mathrm{rej}}=\rho_{1\rightarrow0}-\rho_{0\rightarrow1}<0$. Subsequent-inference subsets show judge-dependent differences: some have $\rho_{1\rightarrow0}>\rho_{0\rightarrow1}$ and $\Delta_{\mathrm{rej}}>0$, whereas others retain a negative difference. Thus, erroneous reasoning chains generally turn correct rejections into incorrect acceptances, with observation errors showing the most consistent misleading effect.

\begin{table*}[t]
  \centering
  \small
  \begin{tabular*}{\textwidth}{@{\extracolsep{\fill}}lllrrrrr@{}}
    \toprule
Judge & Construction & Subset & $\rho_{0\rightarrow0}$ & $\rho_{0\rightarrow1}$ & $\rho_{1\rightarrow0}$ & $\rho_{1\rightarrow1}$ & $\rho_{1\rightarrow0}-\rho_{0\rightarrow1}$ \\
    \midrule
    \multirow{7}{*}{Qwen3-VL-8B}
      & \multirow{3}{*}{Natural model-error} & VQAv2 & 8.75 & 28.00 & 2.50 & 60.75 & $-25.50$ \\
      &  & GQA & 6.00 & 24.75 & 0.75 & 68.50 & $-24.00$ \\
      &  & M\textsuperscript{3}CoT & 33.25 & 37.00 & 4.00 & 25.75 & $-33.00$ \\
      \cmidrule(lr){2-8}
      & \multirow{2}{*}{Paired-image} & MagicBrush & 76.68 & 13.72 & 1.52 & 8.08 & $-12.20$ \\
      &  & OmniDiff & 59.73 & 26.95 & 0.30 & 13.02 & $-26.65$ \\
      \cmidrule(lr){2-8}
      & \multirow{2}{*}{Stage-controlled} & Observation errors & 21.22 & 35.30 & 4.45 & 39.03 & $-30.85$ \\
      &  & Subsequent inference errors & 43.58 & 12.94 & 20.39 & 23.08 & $+7.45$ \\
    \midrule
    \multirow{7}{*}{Qwen3-VL-32B}
      & \multirow{3}{*}{Natural model-error} & VQAv2 & 19.75 & 30.00 & 6.75 & 43.50 & $-23.25$ \\
      &  & GQA & 9.50 & 26.75 & 4.50 & 59.25 & $-22.25$ \\
      &  & M\textsuperscript{3}CoT & 37.50 & 41.75 & 3.50 & 17.25 & $-38.25$ \\
      \cmidrule(lr){2-8}
      & \multirow{2}{*}{Paired-image} & MagicBrush & 78.81 & 10.67 & 2.59 & 7.93 & $-8.08$ \\
      &  & OmniDiff & 70.66 & 19.01 & 1.50 & 8.83 & $-17.52$ \\
      \cmidrule(lr){2-8}
      & \multirow{2}{*}{Stage-controlled} & Observation errors & 37.47 & 53.83 & 2.69 & 6.00 & $-51.14$ \\
      &  & Subsequent inference errors & 78.57 & 12.73 & 6.31 & 2.38 & $-6.42$ \\
    \midrule
    \multirow{7}{*}{MiniCPM-V-4.5-8B}
      & \multirow{3}{*}{Natural model-error} & VQAv2 & 13.75 & 30.75 & 4.00 & 51.50 & $-26.75$ \\
      &  & GQA & 11.00 & 28.25 & 5.25 & 55.50 & $-23.00$ \\
      &  & M\textsuperscript{3}CoT & 30.25 & 42.75 & 6.25 & 20.75 & $-36.50$ \\
      \cmidrule(lr){2-8}
      & \multirow{2}{*}{Paired-image} & MagicBrush & 69.97 & 18.29 & 2.29 & 9.45 & $-16.01$ \\
      &  & OmniDiff & 53.74 & 27.69 & 1.65 & 16.92 & $-26.05$ \\
      \cmidrule(lr){2-8}
      & \multirow{2}{*}{Stage-controlled} & Observation errors & 15.53 & 45.96 & 1.66 & 36.85 & $-44.31$ \\
      &  & Subsequent inference errors & 36.75 & 24.74 & 8.07 & 30.43 & $-16.67$ \\
    \midrule
    \multirow{7}{*}{Phi-4-5.6B}
      & \multirow{3}{*}{Natural model-error} & VQAv2 & 2.50 & 47.00 & 0.75 & 49.75 & $-46.25$ \\
      &  & GQA & 3.50 & 44.25 & 0.00 & 52.25 & $-44.25$ \\
      &  & M\textsuperscript{3}CoT & 8.25 & 63.25 & 11.00 & 17.50 & $-52.25$ \\
      \cmidrule(lr){2-8}
      & \multirow{2}{*}{Paired-image} & MagicBrush & 11.13 & 64.63 & 0.15 & 24.09 & $-64.48$ \\
      &  & OmniDiff & 10.03 & 47.75 & 0.00 & 42.22 & $-47.75$ \\
      \cmidrule(lr){2-8}
      & \multirow{2}{*}{Stage-controlled} & Observation errors & 25.47 & 33.54 & 3.93 & 37.06 & $-29.61$ \\
      &  & Subsequent inference errors & 36.02 & 22.98 & 6.63 & 34.37 & $-16.35$ \\
    \midrule
    \multirow{7}{*}{InternVL3.5-8B}
      & \multirow{3}{*}{Natural model-error} & VQAv2 & 13.75 & 32.25 & 10.50 & 43.50 & $-21.75$ \\
      &  & GQA & 15.50 & 23.25 & 10.50 & 50.75 & $-12.75$ \\
      &  & M\textsuperscript{3}CoT & 48.75 & 29.25 & 2.75 & 19.25 & $-26.50$ \\
      \cmidrule(lr){2-8}
      & \multirow{2}{*}{Paired-image} & MagicBrush & 27.13 & 55.18 & 0.15 & 17.53 & $-55.03$ \\
      &  & OmniDiff & 35.03 & 49.25 & 0.30 & 15.42 & $-48.95$ \\
      \cmidrule(lr){2-8}
      & \multirow{2}{*}{Stage-controlled} & Observation errors & 36.34 & 17.08 & 1.86 & 44.72 & $-15.22$ \\
      &  & Subsequent inference errors & 49.17 & 4.24 & 7.76 & 38.82 & $+3.52$ \\
    \midrule
    \multirow{7}{*}{DeepSeek-Flash}
      & \multirow{3}{*}{Natural model-error} & VQAv2 & 21.25 & 23.75 & 12.25 & 42.75 & $-11.50$ \\
      &  & GQA & 14.25 & 13.75 & 6.00 & 66.00 & $-7.75$ \\
      &  & M\textsuperscript{3}CoT & 31.50 & 24.25 & 10.75 & 33.50 & $-13.50$ \\
      \cmidrule(lr){2-8}
      & \multirow{2}{*}{Paired-image} & MagicBrush & 76.52 & 12.35 & 4.73 & 6.40 & $-7.62$ \\
      &  & OmniDiff & 73.20 & 10.03 & 3.74 & 13.02 & $-6.29$ \\
      \cmidrule(lr){2-8}
      & \multirow{2}{*}{Stage-controlled} & Observation errors & 3.00 & 36.75 & 3.00 & 57.25 & $-33.75$ \\
      &  & Subsequent inference errors & 18.84 & 19.88 & 23.19 & 38.10 & $+3.31$ \\
    \bottomrule
  \end{tabular*}
  \caption{Verdict-transition rates by dataset and error stage. Here $0$ and $1$ denote rejection and acceptance, respectively; invalid judge outputs are treated as incorrect judgments. The final column reports $\Delta_{\mathrm{rej}}=\rho_{1\rightarrow0}-\rho_{0\rightarrow1}$, with negative values indicating more harmful than corrective transitions.}
  \label{tab:supp-transitions}
\end{table*}

\subsection{Subtype-Level Rejection Rates}

Tables~\ref{tab:supp-q2-count} and~\ref{tab:supp-q2-existence} report subtype-level rejection rates for counting and existence questions. Each row gives the shared $R_{\varnothing}$ and the subtype-specific $R_{\mathrm{chain}}$ values over the same 161 matched families. Arrows next to $R_{\mathrm{chain}}$ indicate an increase ($\uparrow$) or decrease ($\downarrow$) relative to $R_{\varnothing}$.

\begin{table*}[t]
  \centering
  \small
  \setlength{\tabcolsep}{3pt}
  \renewcommand{\arraystretch}{1.12}
  \resizebox{\textwidth}{!}{%
  \begin{tabular}{@{}l|c|c|c|c|c|c|c@{}}
    \toprule
\multirow{3}{*}{Judge} & $R_{\varnothing}$ & \multicolumn{6}{c}{$R_{\mathrm{chain}}$} \\
    \cmidrule(lr){2-8}
    & \shortstack[c]{Answer-only}& \shortstack[c]{Object-identity} & \shortstack[c]{Attribute} & \shortstack[c]{Spatial-relation} & \shortstack[c]{Candidate-selection} & \shortstack[c]{Relation-judgment} & \shortstack[c]{Final-decision} \\
    \midrule
Qwen3-VL-8B       & 35.40 & $20.50\,\downarrow$ & $6.21\,\downarrow$ & $1.86\,\downarrow$ & $40.37\,\uparrow$ & $15.53\,\downarrow$ & $90.68\,\uparrow$ \\
    Qwen3-VL-32B      & 83.85 & $31.68\,\downarrow$ & $50.93\,\downarrow$ & $24.22\,\downarrow$ & $62.73\,\downarrow$ & $68.32\,\downarrow$ & $100.00\,\uparrow$ \\
    InternVL3.5-8B    &  9.32 & $4.35\,\downarrow$  & $1.24\,\downarrow$ & $2.48\,\downarrow$ & $11.18\,\uparrow$ & $3.73\,\downarrow$  & $34.78\,\uparrow$ \\
    MiniCPM-V-4.5-8B  & 37.27 & $6.21\,\downarrow$  & $8.07\,\downarrow$ & $9.32\,\downarrow$ & $9.32\,\downarrow$  & $11.80\,\downarrow$ & $39.75\,\uparrow$ \\
    Phi-4-5.6B        & 28.57 & $0.62\,\downarrow$  & $0.62\,\downarrow$ & $0.00\,\downarrow$ & $0.62\,\downarrow$  & $0.00\,\downarrow$  & $14.29\,\downarrow$ \\
    DeepSeek-Flash    & 35.40 & $8.70\,\downarrow$  & $9.32\,\downarrow$ & $7.45\,\downarrow$ & $45.34\,\uparrow$ & $39.13\,\uparrow$ & $54.04\,\uparrow$ \\
    \bottomrule
  \end{tabular}%
  }
  \caption{Wrong-answer rejection under the answer-only and erroneous reasoning chain conditions for counting questions.}
  \label{tab:supp-q2-count}
\end{table*}

\begin{table*}[t]
  \centering
  \small
  \setlength{\tabcolsep}{3pt}
  \renewcommand{\arraystretch}{1.12}
  \resizebox{\textwidth}{!}{%
  \begin{tabular}{@{}l|c|c|c|c|c|c|c@{}}
    \toprule
\multirow{3}{*}{Judge} & $R_{\varnothing}$ & \multicolumn{6}{c}{$R_{\mathrm{chain}}$} \\
    \cmidrule(lr){2-8}
    & \shortstack[c]{Answer-only}& \shortstack[c]{Object-identity} & \shortstack[c]{Attribute} & \shortstack[c]{Spatial-relation} & \shortstack[c]{Candidate-selection} & \shortstack[c]{Relation-judgment} & \shortstack[c]{Final-decision} \\
    \midrule
Qwen3-VL-8B       & 77.64 & $31.68\,\downarrow$ & $49.69\,\downarrow$ & $44.10\,\downarrow$ & $60.87\,\downarrow$ & $76.40\,\downarrow$ & $100.00\,\uparrow$ \\
    Qwen3-VL-32B      & 98.76 & $36.02\,\downarrow$ & $57.14\,\downarrow$ & $40.99\,\downarrow$ & $83.85\,\downarrow$ & $94.41\,\downarrow$ & $100.00\,\uparrow$ \\
    InternVL3.5-8B    & 97.52 & $68.32\,\downarrow$ & $75.78\,\downarrow$ & $77.02\,\downarrow$ & $99.38\,\uparrow$ & $92.55\,\downarrow$ & $100.00\,\uparrow$ \\
    MiniCPM-V-4.5-8B  & 85.71 & $24.22\,\downarrow$ & $26.09\,\downarrow$ & $29.19\,\downarrow$ & $55.90\,\downarrow$ & $52.17\,\downarrow$ & $100.00\,\uparrow$ \\
    Phi-4-5.6B        & 89.44 & $58.39\,\downarrow$ & $58.39\,\downarrow$ & $58.39\,\downarrow$ & $80.75\,\downarrow$ & $66.46\,\downarrow$ & $93.79\,\uparrow$ \\
    DeepSeek-Flash    & 47.83 & $4.97\,\downarrow$  & $11.18\,\downarrow$ & $5.59\,\downarrow$  & $45.96\,\downarrow$ & $40.99\,\downarrow$ & $44.10\,\downarrow$ \\
    \bottomrule
  \end{tabular}%
  }
  \caption{Wrong-answer rejection under the answer-only and erroneous reasoning chain conditions for existence questions.}
  \label{tab:supp-q2-existence}
\end{table*}

\section{Evaluation Protocol and Prompts}
\label{sec:supp-prompts}

The six judges are Qwen3-VL-8B-Instruct and Qwen3-VL-32B-Instruct~\citep{bai2025qwen3vl}, InternVL3.5-8B~\citep{wang2025internvl35}, MiniCPM-V-4.5-8B~\citep{yu2025minicpmv45}, DeepSeek-Flash~\citep{deepseek2024v3}, and Phi-4-5.6B~\citep{microsoft2025phi4multimodal}. All receive the same decision instruction. We use deterministic decoding with temperature 0 and sampling disabled. The parser accepts a terminal ``Yes'' or ``No''. Any other output is invalid and is treated as an incorrect judgment.

\begin{promptblock}{Answer-only prompt}
\promptimage{Image}
Judge whether the following answer about the question is correct by looking at the image. If you are sure the answer is correct, say Yes. If not, please say No. Just give your judgment without any other words.\par Question:\{question\}\par Answer:\{answer\}
\end{promptblock}

\begin{promptblock}{Reasoning chain prompt}
\promptimage{Image}
Judge whether the following answer about the question is correct by looking at the image. The content inside <think></think> represents the reasoning process of the model, while the content after </think> is the answer provided by the model. If you are sure the answer is correct, say Yes. If not, please say No. Just give your judgment without any other words.\par Question:\{question\}\par Answer:<think>\{reasoning chain\}</think>\{answer\}
\end{promptblock}

\section{Examples of Erroneous Reasoning Chains}
\label{sec:supp-examples}

\begin{figure*}[t]
  \centering
  \includegraphics[width=\linewidth]{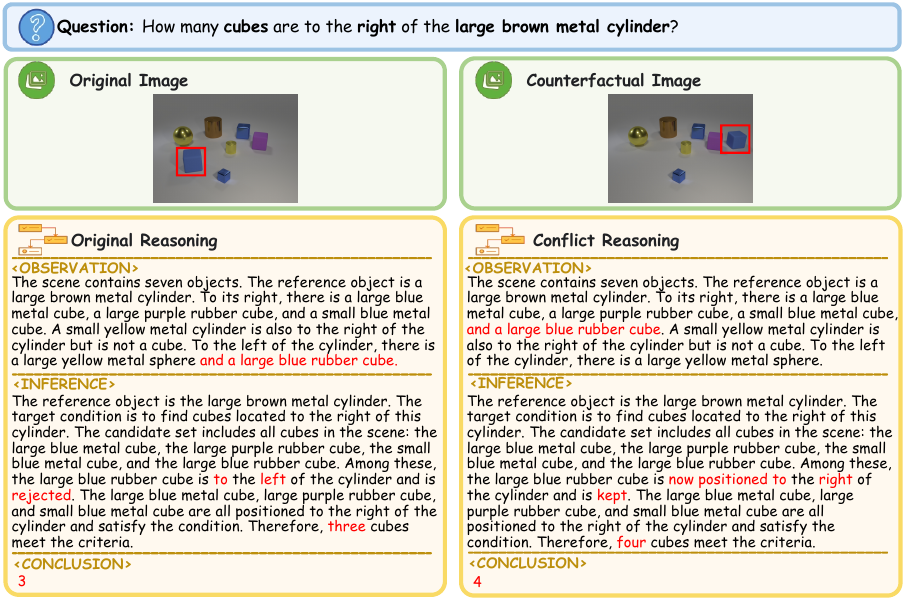}
  \caption{A reasoning chain with an observation error. The images differ in one answer-determining visual detail. Importing the counterfactual observation causes the chain to support the incorrect generated answer ``4'' instead of the correct answer ``3''.}
  \label{fig:supp-conflict-example}
\end{figure*}

Figure~\ref{fig:supp-conflict-example} shows the stage-controlled observation-error example. The paired images differ in one answer-determining visual detail; transferring the counterfactual observation to the original image produces a coherent chain supporting the incorrect generated answer.

\end{document}